\documentclass[onefignum,onetabnum]{siamonline250211}
\usepackage[T1]{fontenc}
\usepackage[utf8]{inputenc}
\usepackage{amsfonts,amssymb,amsopn,bm}
\usepackage{graphicx,booktabs,multirow}
\usepackage{float}
\usepackage{algorithmic}
\usepackage{placeins}
\usepackage{enumitem}
\usepackage{subfigure}
\usepackage{tikz}
\usetikzlibrary{spy}
\setlist[enumerate]{leftmargin=*,itemsep=2pt}
\newsiamremark{remark}{Remark}
\newsiamthm{assumption}{Assumption}
\newcommand{\normm}[1]{\left\|#1\right\|}
\newcommand{\norm}[1]{\left\|#1\right\|}
\newcommand{\R}{\mathbb{R}}
\DeclareMathOperator{\Fix}{Fix}

\DeclareMathOperator*{\argmin}{arg\,min}

\headers{Data-Driven Imaging as Fixed-Point Feasibility}{S. Zhang, K. Deng, Xianchen Zhou, Y. Zeng, and H. Wang}
\title{Data-Driven Imaging as Fixed-Point Feasibility Problem: A Unified Projected Landweber Method with Convergence Guarantees\thanks{This work was supported in part by the National Natural Science Foundation of China under Grants 126011057, 12401419, 12471401.}}
\author{Shuchang Zhang\thanks{School of Mathematics and Computational Science, Xiangtan University, and also with the College of Science, National University of Defense Technology, China.}
\and Kangkang Deng\thanks{College of Science, National University of Defense Technology, China.}
\and Xianchen Zhou\thanks{College of Science, National University of Defense Technology, China.}
\and Yaoyun Zeng\thanks{College of Science, National University of Defense Technology, China.}
\and Hongxia Wang\thanks{College of Science, National University of Defense Technology, China. Corresponding author.}}
\hypersetup{pdftitle={Data-Driven Imaging as Fixed-Point Feasibility Problem: A Unified Projected Landweber Method with Convergence Guarantees},
pdfauthor={Shuchang Zhang, Kangkang Deng, Yaoyun Zeng, Hongxia Wang}}

\begin{document}
\maketitle

\begin{abstract}
Learning-based approaches, such as Plug-and-Play (PnP) denoising prior and Regularization by denoising (RED) combined with first-order optimization algorithms, can effectively solve imaging inverse problems. However, such approaches are typically tied to a single noise model, and RED imposes assumptions on the denoiser that trained networks rarely satisfy, so a unified treatment of Gaussian and non-Gaussian inverse problems is still missing. The strict pseudo-contractive (SPC) denoisers recently developed for this purpose turn a learned prior into a fixed-point set. The Gaussian, Poisson, and salt-and-pepper noise models are each cast as a closed convex set of admissible measurements with an explicit Euclidean projection. Together with the fixed-point prior, this forms exactly the structure of a classical fixed-point feasibility problem, whose operator theory is well developed yet has remained largely separate from data-driven imaging. This identity places data-driven imaging inside that framework, and we develop a unified adaptive Projected Landweber Method (PLM) with convergence guarantees for imaging inverse problems under Gaussian and non-Gaussian noise. Numerical experiments on imaging inverse problems with Gaussian, Poisson, and salt-and-pepper noise verify the effectiveness of PLM.
\end{abstract}


\section{Introduction}\label{sec:introduction}
Imaging inverse problems recover an unknown image from incomplete or degraded measurements. The forward map encodes the acquisition process, whereas the observation model determines how disagreement with measured data should be assessed. A common approach estimates an image by solving
\begin{equation}\label{eq:variational}
 \min_{x\in\R^n}\; \mathcal{D}(Ax,y)+\gamma g(x),
\end{equation}
where $A:\R^n\to\R^m$ is a known linear map, $y\in\R^m$ denotes the measurements, $\mathcal{D}$ is a data fidelity term, $g$ is a regularizer, and $\gamma>0$ balances the two terms. Explicit priors include total variation (TV) and sparsity penalties~\cite{RUDIN1992259,beck2017first}. PnP algorithms replace a proximal step in an optimization algorithm by a denoiser~\cite{Venkatakrishnan2013,zhang2021plug}. The design and analysis of PnP algorithms are grounded in optimization algorithms, proximal splitting algorithms, and fixed-point iteration~\cite{wu2024extrapolated,bredies2024learning,zhang2025hppp,he2025two}. Denoisers include non-local means~\cite{nlm}, BM3D~\cite{Dabov2007}, trainable reaction-diffusion models~\cite{Chen2017}, and DnCNN~\cite{Zhang2017}. Recently, diffusion models~\cite{ho2020denoising} have also been used as PnP denoisers. Coeurdoux et al. were the first to embed a diffusion model as a PnP denoiser within a split Gibbs sampler~\cite{coeurdoux2024pnp}. Almost concurrently, Bouman and Buzzard introduced a related framework, known as generative PnP algorithm~\cite{bouman2023gpnp}. Related developments include principled probabilistic imaging~\cite{wu2024principled}, systematic benchmarks~\cite{zheng2025inversebench}, and deterministic restoration schemes~\cite{zhu2023denoising}. The modular construction separates the forward map and data fidelity term from the denoiser. However, an arbitrary denoiser need not be the proximal map of a regularizer, so convergence and the interpretation of the reconstruction require separate analysis~\cite{Chan2017,ryu2019plug,Buzzard2018,bouman2022foundations}. Relevant analyses address MMSE denoisers~\cite{Xu2020}, online and scalable PnP algorithms~\cite{8616843,Scalable_PnP}, fixed-point and objective convergence~\cite{Nair9380942}, convergent regularization~\cite{PnP_Regularized_method2024}, and prior mismatch~\cite{Prior_Mismatch2024}. 

RED introduces the functional $g(x)=\tfrac12 x^{\mathsf T}(x-Tx)$~\cite{Romano2017}. Its familiar gradient expression $\nabla g(x)=x-Tx$ requires additional conditions, including local homogeneity and Jacobian symmetry in the differentiable setting. These conditions need not hold for a trained neural denoiser~\cite{SMD,bouman2022foundations}. Based on the idea of RED, parametering the gradient of the regularizer with a neural network is a promising approach, learned gradient-driven denoisers and proximal networks provide additional connections between learned priors and optimization~\cite{NEURIPS2021_97108695,Hurault2021GradientSD,hurault2022proximal,hurault2024convergent,fang2024whats,goujon2024learning,goujon2026data}. Yukawa and Yamada provided a summary of this class of monotone Lipschitz-gradient denoisers ~\cite{yukawa2025monotone}.

Learning a denoising operator can strike a balance between convergence guarantees and reconstruction quality in both PnP and RED methods. These methods require the power method to be used to constrain the spectral radius of the denoiser Jacobian. Ryu et al. enforced the contractivity of $I-D_\sigma$ ($D_\sigma$ is a denoiser, $I$ is the identify) during training via the real spectral normalization (RealSN) technique, and established the fixed-point convergence of the PnP-ADMM and PnP-PGD methods~\cite{ryu2019plug}. Pesquet et al.   pioneered Spectral Regularization (SR): to make \(D_\sigma\) non-expansive (i.e., \(2D_\sigma - I\) is non-expansive), they added a spectral regularizer \(\min\{1 - \epsilon, \|2\nabla D_\sigma (x) - I\|_*\}\) to the loss, ensuring \(\|2\nabla D_\sigma (x)  -I\|_* \leq 1\)~\cite{pesquet2021learning,belkouchi2025learning}. Wei et al. used the SR method to learn pseudo-contractive denoisers, which is a more general class than non-expansive denoisers, and established the convergence of PnP-PGD and PnP-ADMM methods~\cite{Wei2024}. Subsequently, they used the Helmholtz Decomposition to learn cocoercive conservative denoisers, and the CoCo-ADMM and CoCo-PEGD algorithms were proposed to solve Poisson inverse problems~\cite{wei2026learning}. Zhang et al. established the connection between gradient-step denoisers and strictly pseudo-contractive operators, unifying algorithmic theory with practice~\cite{zhang2026rethinking,zhang2026sam}.

Fixed-point approaches offer a different interpretation for learning-based methods~\cite{combettes2021fixed}. It is worth mentioning that a likelihood-constrained model for Poisson image restoration  was first proposed by Shunsuke Ono and Isao Yamada, where a convex prior such as the Moreau envelope of the nonsmooth TV term is minimized over the level set of the negative log-likelihood~\cite{ono2013poisson}. By characterizing the level set as the fixed-point set of a quasi-nonexpansive operator, the model can be solved efficiently with the hybrid steepest descent (HSD) method~\cite{yamada2001hybrid,Yamada2005}. In particular, RED-PRO minimizes a data fidelity term over the fixed-point set of a demicontractive denoiser ($g$ in~\eqref{eq:variational} is the indicator of the denoiser)~\cite{cohen2021regularization}, using the HSD framework. RED-PRO assumes the image lies in the fixed-point set of the denoiser and further constrains it to lie on a low-dimensional manifold. Heaton et al. proposed an approximate method for manifold projection~\cite{heaton2022wasserstein}. Constrained RED (CRED) instead places a data fidelity constraint on the measurements and uses RED~\cite{Cascarano2023ConstrainedRB}, relating the data tolerance to the discrepancy principle~\cite{Engl1987}. 

However, it is difficult for existing  modeling approaches to cover different noise types. Learning-based approaches (e.g., PnP and RED methods) are usually designed for a single noise imaging inverse problem, with limited unified algorithmic framework across Gaussian and non-Gaussian noise. Learning-based algorithms developed for inverse problems with Gaussian noise are typically not directly applicable to non-Gaussian noise settings. In practice, each noise model often requires a separate algorithm, and a new noise model usually necessitates a specially designed reconstruction method. Consequently, the generalizability of the algorithms is relatively limited. Regularization parameters and step sizes of learning-based approaches still require tedious manual tuning. Moreover, Current RED theory relies on overly strong denoiser assumptions, and CRED largely inherits these RED assumptions, which are often unrealistic in practice. Interpreting a denoiser as the proximal operator of a convex regularizer requires firmly nonexpansiveness, while combining denoiser priors with first-order optimization methods typically requires manual tuning of step sizes and regularization parameters. Formulating the data-fidelity term as a constraint avoids regularization parameter selection~\cite{ono2013poisson}, and learning deep denoiser with theoretical guarantees has advanced rapidly~\cite{ryu2019plug,MMO2021,Hurault2021GradientSD,hurault2024convergent,belkouchi2025learning,Wei2024,zhang2026rethinking,wei2026learning}. These developments motivate studying the data-driven fixed-point prior and measurement conditions directly as a fixed-point feasibility problem. To solve various data-driven imaging inverse problems under Gaussian and non-Gaussian noise, we consider
\begin{equation}\label{eq:feasibility}
 \text{find }x\in F:=\Fix(T)\cap A^{-1}(Q_y),
\end{equation}
where $ \Fix(T):=\{x\in\R^n:Tx=x\}, A^{-1}(Q_y):=\{x\in\R^n:Ax\in Q_y\}$. The set $Q_y\subset\R^m$ is a nonempty closed convex set of admissible measurements, and $Q_y$ encodes agreement with the observations, Table~\ref{tab:noise-projection-summary} summarizes the Euclidean projections for different noise models. The denoiser $T$ encodes the prior through its fixed points, which is assumed to be SPC operator, i.e., for any $x,y \in \mathbb{R}^n$, it holds that
$$ 
\norm{Tx-Ty}^2 \leq \norm{x-y}^2 +d\norm{(I-T)x-(I-T)y}^2, d<1.
$$
This is a split convex feasibility problem once $\Fix(T)$ is closed and convex~\cite{Censor1994,Yang2004}. The formulation does not require an explicit regularization potential. Its measurement threshold can be initialized from the noise model, observation dimension, and a chosen coverage level. We derive such calibrations below, including a finite-sample bound for symmetric salt-and-pepper noise. This gives a statistical basis for the data constraint before any reconstruction-driven refinement. The denoiser and relaxation parameters remain separate modeling choices.
\begin{table}[!htbp]
\centering
\caption{Measurement constraints and Euclidean projections for three noise
(Gaussian, salt-and-pepper, Poisson) models calibrated in Section~\ref{sec:radius-calibration}.}
\label{tab:noise-projection-summary}
\begingroup
\footnotesize
\setlength{\tabcolsep}{3pt}
\renewcommand{\arraystretch}{1.15}
\begin{tabular}{@{}p{0.14\linewidth}p{0.31\linewidth}p{0.50\linewidth}@{}}
\toprule
Noise model & Initial radius estimate & Euclidean projection $P_{Q_y}(z)$ \\
\midrule
\raggedright Gaussian\par
($\ell_2$ ball)
& $\|z-y\|_2\leq\rho_{\mathrm G}$,\par
  $\rho_{\mathrm G}=\sigma\sqrt{q_{m,1-\vartheta}}$\par
  (exact coverage)
& $\displaystyle
  \begin{cases}
    z,&\|r\|_2\leq\rho_{\mathrm G},\\[2pt]
    y+\dfrac{\rho_{\mathrm G}}{\|r\|_2}r,&\text{otherwise}.
  \end{cases}$ \\
\addlinespace[4pt]
\raggedright Salt-and-pepper\par
($\ell_1$ surrogate)
& $\|z-y\|_1\leq\rho_{\mathrm{SP}}$,\par
  $\rho_{\mathrm{SP}}$ from~\eqref{eq:radius-sp}\par
  (finite-sample coverage)
& $[P_{Q_y}(z)]_i=y_i+\operatorname{sign}(r_i)(|r_i|-t)_+$.\par
  Take $t=0$ if $\|r\|_1\leq\rho_{\mathrm{SP}}$; otherwise
  choose $t\geq0$ so that\par
  $\displaystyle\sum_i(|r_i|-t)_+=\rho_{\mathrm{SP}}$. \\
\addlinespace[4pt]
\raggedright Poisson\par
(KL sublevel set)
& $z\geq0$, $D(y\,\|\,z)\leq\delta_{\mathrm P}$,\par
  $\displaystyle\delta_{\mathrm P}=\frac{q_{m,1-\vartheta}}{2P}$\par
  (large-count approximation)
& For $\delta_{\mathrm P}>0$, return $z_+$ if
  $D(y\,\|\,z_+)\leq\delta_{\mathrm P}$; otherwise return $v(t)$, where\par
  $\displaystyle v_i(t)=\frac{z_i-t+\sqrt{(z_i-t)^2+4t y_i}}{2}$,\par
  $t>0$ satisfies $D(y\,\|\,v(t))=\delta_{\mathrm P}$. \\
\bottomrule
\end{tabular}
\par\smallskip
\begin{minipage}{\linewidth}
Here $z\in\R^m$, $r=z-y$, $(s)_+=\max\{s,0\}$, and $z_+$ is
componentwise. The quantile $q_{m,1-\vartheta}$ is for $\chi_m^2$;
$m$ counts measured scalars and $\vartheta$ is the failure probability.
For Poisson data, $y=c/P$ and $D$ is defined in~\eqref{eq:poisson-discrepancy};
$\delta_{\mathrm P}=\delta_{\mathrm P}^{\mathrm{norm}}$ uses normalized intensity units.
Any zero radius or threshold gives projection $y$; in particular,
$\rho_{\mathrm{SP}}=0$ when $p=0$. All projections minimize Euclidean
distance, including the projection onto the KL set, which is not a norm ball.
\end{minipage}
\endgroup
\end{table}

Our algorithm combines a classical extrapolated Landweber correction with a relaxed denoiser evaluation. Adaptive Landweber steps and their convergence theory are established tools in split feasibility~\cite{Lopez2012,AndrzejCegielski2020}. The distinction from RED-PRO is the reconstruction criterion: \eqref{eq:feasibility} seeks a fixed point that satisfies a prescribed measurement tolerance, rather than minimizing the data fidelity over fixed points. The distinction from CRED is the prior constraint, which is expressed directly through $\Fix(T)$ rather than through a RED.

The contributions and their scope are as follows.
\begin{enumerate}
 \item {\bf Novel Modeling}. We describe a common fixed-point feasibility problem for Gaussian, impulsive, and Poisson imaging. In subsection~\ref{sec:radius-calibration}, we derive theoretical guidance for radius tuning under different noise models, instead of performing blind parameter search.
 \item {\bf Unified Algorithm}. We propose a unified \textbf{P}rojected \textbf{L}andweber \textbf{M}ethod (PLM) with a relaxed SPC denoiser shown in Algorithm~\ref{alg:plm}, further establish the convergence of PLM proved in the Theorem~\ref{thm:convergence}. The proposed PLM is a unified algorithm for Gaussian and non-Gaussian imaging inverse problems.
 \item {\bf Gaussian and non-Gaussian Experiments}. In the numerical experiments, we performed Gaussian and non-Gaussian experiments, including Poisson and salt-and-pepper noise, to demonstrate the advantages of our algorithm. For Gaussian noise, we compared our method with basic PnP algorithms, the RED method, and their variants. For Poisson inverse problem, we compare state-of-the-art reconstruction methods for RGB Poisson deblurring on test images at peaks 100, 50, and 40. For salt-and-pepper noise, we mainly compared it with the classical Chambolle--Pock (CP) algorithm~\cite{chambolle2011first}. Our method provides convergence guarantees while also delivering competitive restoration performance.
\end{enumerate}

Section~\ref{sec:model} defines the discrepancy sets, their projections, and the statistical radius calibration. Section~\ref{sec:theory} presents the algorithm and proves convergence using the operator results in Appendix~A of the supplementary material. Section~\ref{sec:experiments} reports Gaussian and non-Gaussian experiments, and Section~\ref{sec:discussion} discusses their implications.

\section{Fixed-point feasibility problem}\label{sec:model}
We work in finite-dimensional Euclidean spaces. The norm $\|\cdot\|$ and inner product $\langle\cdot,\cdot\rangle$ are Euclidean unless stated otherwise, and $A^{\mathsf T}$ denotes the transpose of $A$. For a nonempty closed convex set $Q$, its metric projection is
\begin{equation*}
 P_Q(z):=\argmin_{v\in Q}\tfrac12\|v-z\|^2.
\end{equation*}
\subsection{Data fidelity constraints and fixed-point prior}
Let $\ell_y:\R^m\to(-\infty,+\infty]$ be a proper lower semicontinuous convex discrepancy and let $\delta$ be a threshold for which
\begin{equation*} Q_y(\delta):=\{z\in\R^m:\ell_y(z)\leq\delta\}
\end{equation*}
is nonempty. This sublevel set is closed and convex. The examples below make different choices of $\ell_y$ and its domain.

The prior constraint is $x\in\Fix(T)$. It asks for an image unchanged by the chosen denoiser at its fixed operating parameters. This is an implicit modeling choice, not an assertion that a natural-image manifold equals $\Fix(T)$. Under the strict pseudocontractivity assumption in Section~\ref{sec:theory}, this set is closed and convex~\cite{cegielski2012iterative}. Such a convex constraint can be useful for reconstruction even though the set of natural images is generally not convex.

Consistency, $F=\Fix(T)\cap A^{-1}(Q)\ne\varnothing$, is a substantive assumption. Neither $\Fix(T)\ne\varnothing$ nor $Q\ne\varnothing$ alone implies it. Even if the true image $x^\dagger$ satisfies $Ax^\dagger\in Q$, it need not satisfy $Tx^\dagger=x^\dagger$. Conversely, an algorithm may find a feasible point without recovering $x^\dagger$.

\subsection{Gaussian observations}
For $y=Ax^\dagger+\eta$, with $\eta\sim\mathcal N(0,\sigma^2 I_m)$ and $\sigma>0$, consider
\begin{equation}\label{eq:gaussian-set}
 Q_2(\rho):=\{z:\|z-y\|\leq\rho\},\qquad \rho\geq0.
\end{equation}
The projection has the radial form
\begin{equation*}
 P_{Q_2(\rho)}(z)=
 \begin{cases}
 z,&\|z-y\|\leq\rho,\\
 y+\dfrac{\rho}{\|z-y\|}(z-y),&\|z-y\|>\rho.
 \end{cases}
\end{equation*}
The scale $\sigma\sqrt m$ is the root mean squared norm of the noise. Section~\ref{sec:radius-calibration} gives a quantile-based radius with prescribed coverage, so the radius can be initialized from the noise statistics. The empirical rule $\rho=\epsilon\sigma_\eta\sqrt m$ used in some experiments instead combines an estimated noise level $\sigma_\eta$ with a positive refinement factor $\epsilon$.

\subsection{Absolute-deviation constraints for impulsive corruption}
A robust alternative to a quadratic discrepancy is
\begin{equation*} Q_1(\rho):=\{z:\|z-y\|_1\leq\rho\},\qquad \rho\geq0.
\end{equation*}
The absolute-deviation discrepancy is the negative log-likelihood, up to scaling and an additive constant, for independent zero-location Laplace errors with a common scale. It also provides a convex surrogate for observations corrupted by large errors. Salt-and-pepper corruption replaces selected pixel values and is not an additive Laplace model. 

If $\|z-y\|_1\leq\rho$, then $P_{Q_1(\rho)}(z)=z$. For $\rho=0$, the projection is $y$. Otherwise, when $\|z-y\|_1>\rho>0$, it is given componentwise by
\begin{equation*} [P_{Q_1(\rho)}(z)]_i
 =y_i+\operatorname{sign}(z_i-y_i)\max\{|z_i-y_i|-t,0\},
\end{equation*}
where the unique $t\in(0,\|z-y\|_\infty)$ satisfies
\begin{equation*}
 \sum_{i=1}^m\max\{|z_i-y_i|-t,0\}=\rho.
\end{equation*}
\subsection{Poisson observations}
For independent photon counts $c_i\sim\operatorname{Poisson}(P(Ax^\dagger)_i)$ with known exposure $P>0$, write the normalized observations as $y_i=c_i/P$. Predicted intensities must be nonnegative. Define the generalized Kullback--Leibler discrepancy
\begin{equation}\label{eq:poisson-discrepancy}
 D(y\,\|\,z)=\sum_{i=1}^m d(y_i,z_i),\quad
 d(a,b)=
 \begin{cases}
 a\log(a/b)+b-a,&a>0,\ b>0,\\
 b,&a=0,\ b\geq0,\\
 +\infty,&\text{otherwise}.
 \end{cases}
\end{equation}
For nonnegative observations, $D$ is a nonnegative, proper, lower semicontinuous convex function of $z$, with $D(y\,\|\,z)=0$ exactly when $z=y$. The count-space quantity $D(c\,\|\,Pz)=P D(y\,\|\,z)$ is the negative log-likelihood up to a constant independent of $z$. Thus
\begin{equation}\label{eq:poisson-set}
 Q_{\mathrm P}(\delta):=\{z:D(y\,\|\,z)\leq\delta\},\qquad \delta\geq0,
\end{equation}
is nonempty, closed, and convex. 
The algorithm requires a Euclidean projection onto \eqref{eq:poisson-set}, rather than a Bregman projection. The following characterization is Lemma~2.2 of~\cite{teuber2013minimization}, restated in our notation and extended to nonnegative observations; its explicit form appears in~\cite{bardsley2009total,bioucas2010multiplicative}. 
\begin{proposition}[Euclidean projection onto a Poisson discrepancy set]\label{prop:poisson-projection}
Let $y\in\R_+^m$ and $z\in\R^m$, and write $z_+=(\max\{z_i,0\})_i$. If $\delta=0$, then $P_{Q_{\mathrm P}(\delta)}(z)=y$. If $\delta>0$ and $D(y\,\|\,z_+)\leq\delta$, then the projection is $z_+$. In all other cases with $\delta>0$, the projection is $v(t)$ for a scalar $t>0$ satisfying $D(y\,\|\,v(t))=\delta$, where
\begin{equation}\label{eq:poisson-projection}
 v_i(t)=\frac{z_i-t+\sqrt{(z_i-t)^2+4t y_i}}{2}.
\end{equation}
For $y_i=0$, this expression is $\max\{z_i-t,0\}$.
\end{proposition}
\begin{proof}
The zero sublevel set is $\{y\}$, proving the first case. In the second case, $z_+$ is the projection onto the nonnegative orthant and is also in $Q_{\mathrm P}(\delta)$; hence it minimizes the distance over this smaller set.

For $t>0$, minimize $\tfrac12\|v-z\|^2+tD(y\,\|\,v)$ over $v\geq0$. The objective is strictly convex. For $y_i>0$, its componentwise optimality equation is $v_i-z_i+t(1-y_i/v_i)=0$, whose positive root is \eqref{eq:poisson-projection}. For $y_i=0$, minimizing the quadratic plus $t v_i$ over $v_i\geq0$ gives $\max\{z_i-t,0\}$.

The map $t\mapsto D(y\,\|\,v(t))$ is continuous for $t>0$ and nonincreasing: adding the optimality inequalities for two penalty values proves this monotonicity. As $t\downarrow0$, its limit is $D(y\,\|\,z_+)$, allowing the value $+\infty$. As $t\to\infty$, $v(t)\to y$ and the discrepancy tends to zero. Thus a scalar $t>0$ with discrepancy $\delta$ exists in the remaining case. For every feasible $u$, optimality of $v(t)$ in the penalized problem implies
\begin{equation*}
 \tfrac12\|v(t)-z\|^2+t\delta
 \leq\tfrac12\|u-z\|^2+tD(y\,\|\,u)
 \leq\tfrac12\|u-z\|^2+t\delta.
\end{equation*}
Therefore $v(t)$ is the unique Euclidean projection.
\end{proof}

\subsection{Statistical calibration of the fidelity radius}
\label{sec:radius-calibration}

The noise model provides a computable starting radius, reducing the need
for an unrestricted parameter search. Let $b=Ax^\dagger$ be the fixed
noise-free observation, let $m$ count the measured scalars, and choose a
failure probability $\vartheta\in(0,1)$. The calibration target is
$\mathbb P\{b\in Q_y\}\geq1-\vartheta$.
The dimension is that of the observation, including its actual channels:
downsampling reduces $m$, whereas replicating a grayscale image for a
network does not increase it. Write $\ell=\log(1/\vartheta)$ and let
$q_{m,1-\vartheta}$ denote a chi-squared quantile.

\paragraph{Gaussian observations}
For independent noise of known standard deviation $\sigma>0$,
$\|y-b\|^2/\sigma^2\sim\chi_m^2$. Consequently, the radius
\begin{equation}
\label{eq:radius-gaussian}
 \rho_{\mathrm G}=\sigma\sqrt{q_{m,1-\vartheta}}
\end{equation}
gives exact coverage $\mathbb P\{b\in Q_2(\rho_{\mathrm G})\}
=1-\vartheta$. The common reference $\sigma\sqrt m$ is the
root-mean-square noise norm, rather than an upper confidence radius.
The value in~\eqref{eq:radius-gaussian} is a radius for the norm
constraint~\eqref{eq:gaussian-set}; a squared-norm constraint uses its square.

\paragraph{Symmetric salt-and-pepper replacement}
Assume $b_i\in[L,U]$, $\Delta=U-L>0$, and independent replacements
\begin{equation}
\label{eq:radius-sp-model}
 y_i=
 \begin{cases}
 b_i,&\text{with probability }1-p,\\
 L,&\text{with probability }p/2,\\
 U,&\text{with probability }p/2,
 \end{cases}
 \qquad 0\leq p\leq1.
\end{equation}
The following specialization of Bernstein's inequality gives a radius
that uses $m,p,\Delta$, and $\vartheta$, without requiring the clean image.

\begin{proposition}[A finite-sample replacement-noise radius]
\label{prop:radius-sp}
Under~\eqref{eq:radius-sp-model}, let
\begin{equation*}
 \mu=\frac{mp\Delta}{2},\qquad
 V=\frac{m\Delta^2p(2-p)}4,\qquad M=\Delta(1-p/2).
\end{equation*}
For $p>0$, define
\begin{equation}
\label{eq:radius-sp}
 \rho_{\mathrm{SP}}=
 \min\left\{m\Delta,\;
 \mu+\frac{M\ell}{3}
 +\sqrt{2V\ell+\left(\frac{M\ell}{3}\right)^2}\right\}.
\end{equation}
Then $\mathbb P\{\|y-b\|_1\leq\rho_{\mathrm{SP}}\}
\geq1-\vartheta$. For $p=0$, take $\rho_{\mathrm{SP}}=0$.
\end{proposition}
\begin{proof}
Put $a_i=b_i-L$ and $X_i=|y_i-b_i|$. Direct calculation gives $ \mathbb E X_i=p\Delta/2$ and  
\begin{equation*}
 \operatorname{Var}(X_i)
 =\frac p2\bigl(a_i^2+(\Delta-a_i)^2\bigr)
   -\frac{p^2\Delta^2}{4}
 \leq\frac{\Delta^2p(2-p)}4.
\end{equation*}
Thus $\mathbb E\sum_iX_i=\mu$ exactly, independently of image
content. The centered independent variables $Z_i=X_i-\mathbb EX_i$
satisfy $|Z_i|\leq M$ and $\sum_i\mathbb E Z_i^2\leq V$. If $0<h<3/M$, using
$\mathbb E|Z_i|^j\leq M^{j-2}\mathbb E Z_i^2$ and
$j!\geq2\cdot3^{j-2}$ for $j\geq2$, yields
\begin{equation*}
 \mathbb E\exp\!\left(hZ_i\right) = 1 + h\mathbb E Z_i + \sum_{j=2}^\infty \frac{h^j}{j!} \mathbb E Z_i^j
 \leq  1+ \frac{\mathbb{E} Z_i^2h^2}{2(1-hM/3)} 
\end{equation*} 
Thus,
\begin{equation*}
   \log\mathbb E\exp\!\left(h\sum_iZ_i\right)  = \sum_{i}\log \mathbb{E} \exp(hZ_i)  \leq\frac{h^2V}{2(1-hM/3)}.
\end{equation*} 
For $p>0$, the Chernoff bound with $h=t/(V+Mt/3)$ therefore gives
\begin{equation*}
 \mathbb P\left\{\sum_iX_i-\mu\geq t\right\}
 \leq \exp\left(-ht+\log\mathbb E\exp\!\left(h\sum_iZ_i\right)\right)\leq \exp\!\left(-\frac{t^2}{2(V+Mt/3)}\right).
\end{equation*}
Setting the exponent to $-\ell$ and taking the positive root gives
the margin in~\eqref{eq:radius-sp}. The deterministic bound
$\sum_iX_i\leq m\Delta$ justifies the truncation.
For $p=0$, $y=b$ almost surely.
\end{proof}
\paragraph{Poisson observations and exposure units}
For exposure $P>0$, suppose $c_i\sim\operatorname{Poisson}(\nu_i)$
independently, with $\nu_i=Pb_i$, and let $y=c/P$. The discrepancy
defined in~\eqref{eq:poisson-discrepancy} satisfies the exact identity
\begin{equation*}
 D(c\,\|\,Pb)=P D(y\,\|\,b).
\end{equation*}
The count-space quantity $D(c\,\|\,Pb)$ is half the Poisson deviance.
For fixed $m$ and all mean counts
$\nu_i$ tending to infinity, a Taylor expansion and the Poisson
normal approximation give
\[
 2D(c\,\|\,\nu)
 =\sum_i\frac{(c_i-\nu_i)^2}{\nu_i}+o_{\mathbb P}(1)
 \;\Longrightarrow\;\chi_m^2.
\]
This motivates the large-count initialization
\begin{equation*}
 \delta_{\mathrm P}^{\mathrm{count}}
 =\tfrac12 q_{m,1-\vartheta},\qquad
 \delta_{\mathrm P}^{\mathrm{norm}}
 =\frac{q_{m,1-\vartheta}}{2P}.
\end{equation*}
The first threshold constrains $D(c\,\|\,PAx)$; the second constrains
$D(y\,\|\,Ax)$. Multiplying image units by $255$ and adjusting the
exposure to preserve the physical counts leaves the count-unit
threshold unchanged. By contrast, Gaussian and salt-and-pepper norm
radii scale with the image intensity units.

At low counts, calibration can use the Poisson distribution directly.
For $C\sim\operatorname{Poisson}(\nu)$, define
$a(\nu)=\mathbb E[d(C,\nu)]$ and
$v(\nu)=\operatorname{Var}[d(C,\nu)]$, evaluated by summing the
Poisson probabilities; both are zero at $\nu=0$. At known intensities,
the total mean and variance are $\sum_i a(\nu_i)$ and
$\sum_i v(\nu_i)$, rather than universally $m/2$.
A practical initialization obtains a pilot mean $\widehat\nu$, simulates
$c^{(r)}\sim\operatorname{Poisson}(\widehat\nu)$, and takes the empirical
$(1-\vartheta)$ quantile of $D(c^{(r)}\,\|\,\widehat\nu)$ while holding
$\widehat\nu$ fixed. This is a plug-in calibration when the true
intensities are unknown. Increasing the image dimension alone does not
justify the large-count approximation in dark regions.

\begin{table}[tbp]
\centering
\caption{Statistical initial values at $\vartheta=0.05$:
$\sigma=0.01$ for Gaussian noise and $p=0.25$, $\Delta=1$ for
independent salt-and-pepper replacement. The Poisson threshold is a
large-count approximation in count units.}
\label{tab:radius-initial-values}
\small
\begin{tabular}{lrr}
\toprule
 & $256\times256$ gray & $480\times320$ RGB\\
 & $m=65536$ & $m=460800$\\
\midrule
Gaussian RMS scale $\sigma\sqrt m$ & 2.560000 & 6.788225\\
Gaussian exact radius $\rho_{\mathrm G}$ & 2.571627 & 6.799854\\
Salt-and-pepper mean $\mu$ & 8192 & 57600\\
Bernstein radius $\rho_{\mathrm{SP}}$ & 8400.111738 & 58150.392250\\
Poisson threshold $\delta_{\mathrm P}^{\mathrm{count}}$
 & 33066.317741 & 231190.097847\\
\bottomrule
\end{tabular}
\end{table}

Table~\ref{tab:radius-initial-values} illustrates these directly
computable initial values. We distinguish a statistical radius
$r_{\mathrm{stat}}$, an empirical choice
$r_{\mathrm{used}}=s\,r_{\mathrm{stat}}$, and an observation-based
heuristic $\widehat r_{\mathrm{obs}}$. The default $s=1$ retains the
stated calibration; a smaller $s$ trades its coverage margin for a
tighter data constraint. A scale applied to the mean $\mu$ has a
different reference and should be reported as such. In particular, a
tuned \texttt{observed} salt-and-pepper radius is an empirical choice,
not the finite-sample radius of Proposition~\ref{prop:radius-sp}.
Record the initialization rule, any scale, and the final radius, then
hold the resulting constraint fixed during~\eqref{eq:plm}.
The coverage statements concern $Ax^\dagger\in Q_y$; if also
$x^\dagger\in\Fix(T)$, this event implies the consistency required
by Theorem~\ref{thm:convergence}.
\section{Projected Landweber method and convergence analysis}\label{sec:theory-landweber}
\label{sec:theory}

We analyze~\eqref{eq:feasibility} through the properties of the Landweber
operator. Supplementary material collects the required results,
cited below by their numbers in that appendix:
firm nonexpansiveness and fixed-point identities, strong
quasi-nonexpansiveness (SQNE), preservation of weak regularity under
extrapolation and composition
\cite{Cegielski2016,Cegielski2018,AndrzejCegielski2020}.
The convergence proof below applies this sequence of operator results
to the relaxed denoiser and the extrapolated Landweber step.

\subsection{The Landweber operator and the relaxed denoiser}
\label{sec:iteration}

Throughout this section, $Q\subset\R^m$ is nonempty, closed, and convex,
$A:\R^n\to\R^m$ is linear, and $T:\R^n\to\R^n$ is
$d$-strictly pseudocontractive for some $d<1$, meaning
\begin{equation*} \|Tx-Ty\|^2\leq\|x-y\|^2+
 d\|(I-T)x-(I-T)y\|^2, \forall x,y\in\R^n.
\end{equation*}
We assume $F=\Fix(T)\cap A^{-1}(Q)\ne\varnothing$.
Negative $d$ is allowed: $d=0$ and $d=-1$ give nonexpansiveness
and firm nonexpansiveness, respectively. These are assumptions on
the complete denoiser and the compatibility of the two constraints.

For $A\ne0$, define the Landweber operator
$L:=\mathcal L\{P_Q\}$ by
\begin{equation*} Lx=x+\frac{1}{\|A\|^2}A^{\mathsf T}(P_Q(Ax)-Ax).
\end{equation*}
Write $r(x)=P_Q(Ax)-Ax$ and define
\begin{equation*} \tau(x)=
 \begin{cases}
 \displaystyle\frac{\|A\|^2\|r(x)\|^2}
 {\|A^{\mathsf T}r(x)\|^2},&r(x)\ne0,\\[1ex]
 1,&r(x)=0.
 \end{cases}
\end{equation*}
The denominator is nonzero when $r(x)\ne0$ and that $\tau(x)\geq1$~\cite[Theorem 4.1]{Cegielski2016}. The extrapolated Landweber operator $L_\tau:=\mathcal L_\tau\{P_Q\}$ is
\begin{equation*} L_\tau x=x+\tau(x)(Lx-x).
\end{equation*}
Substitution cancels $\|A\|^2$, giving the displacement~\cite{Lopez2012}
\begin{equation*} s(x):=L_\tau x-x=
 \begin{cases}
 \displaystyle\frac{\|r(x)\|^2}{\|A^{\mathsf T}r(x)\|^2}
 A^{\mathsf T}r(x),&r(x)\ne0,\\[1ex]
 0,&r(x)=0.
 \end{cases}
\end{equation*}
Thus evaluating $L_\tau$ requires no estimate of $\|A\|$.

For an operator $U$ with a fixed point, $\rho$-SQNE means that for any $p\in\Fix(U)$, it holds
\[
 \|Ux-p\|^2\leq\|x-p\|^2-\rho\|Ux-x\|^2,
\]
The properties used below are from~\cite[Lemma 4.3]{AndrzejCegielski2020} and~\cite[Proposition 2.2]{Bartz2022}, respectively:
\begin{enumerate}
 \item $L$ is firmly nonexpansive,
 $\Fix(L)=\Fix(L_\tau)=A^{-1}(Q)$, and $L_\tau$ is $1$-SQNE.
 \item For $0<w<1-d$, the relaxed denoiser
 $T_w=(1-w)I+wT$ is $w/(1-d)$-averaged and
 $(1-d-w)/w$-SQNE, with
 $\Fix(T_w)=\Fix(T)$. In particular, $\Fix(T)$ is closed and convex.
\end{enumerate}
\subsection{Convergence of PLM}
Define
\begin{equation*} S_k=I+\lambda_k(L_\tau-I),\qquad
 U_k=T_{w_k},\qquad V_k=U_k\circ S_k.
\end{equation*}
The projected Landweber method (PLM) is
\begin{equation}\label{eq:plm}
 z^k=S_kx^k=x^k+\lambda_k s(x^k),\qquad
 x^{k+1}=U_kz^k=V_kx^k,
\end{equation}
starting from any $x^0\in\R^n$, with
\begin{equation}\label{eq:parameter-bounds}
 0<\underline\lambda\leq\lambda_k\leq\overline\lambda<2,
 \qquad
 0<\underline w\leq w_k\leq\overline w<1-d.
\end{equation}
The choice $\lambda_k=1$ and $w_k=w$ yields the fixed-operator
iteration $x^{k+1}=T_wL_\tau x^k$. Allowing uniformly interior
relaxations uses the sequence version of the same composition
and weak regularity results in Appendix~A of the supplementary material.

\begin{algorithm}[tbp]
\caption{Projected Landweber method with a relaxed SPC denoiser}
\label{alg:plm}
\begin{algorithmic}[1]
\REQUIRE  The initial radius is estimated as described in Section~\ref{sec:radius-calibration}. Given the pretrained SPC denoiser $T$, and $x^0\in\R^n$, fixed $Q,A$, iteration count $K$, and parameters satisfying~\eqref{eq:parameter-bounds}.
\FOR{$k=0,\ldots,K-1$}
\STATE $r^k=P_Q(Ax^k)-Ax^k$.
\IF{$r^k=0$}
\STATE $\ell^k=x^k$.
\ELSE
\STATE $g^k=A^{\mathsf T}r^k$, $\alpha_k=\|r^k\|^2/\|g^k\|^2$.
\STATE $\ell^k=x^k+\alpha_k g^k$ \hfill (evaluate $L_\tau x^k$).
\ENDIF
\STATE $z^k=(1-\lambda_k)x^k+\lambda_k\ell^k$ \hfill (evaluate $S_kx^k$).
\STATE $x^{k+1}=(1-w_k)z^k+w_kTz^k$ \hfill (evaluate $U_kz^k$).
\ENDFOR
\ENSURE Approximate feasible image $x^K$.
\end{algorithmic}
\end{algorithm}
\label{sec:convergence}

\begin{theorem}[Convergence]
\label{thm:convergence}
Assume that $ T $ is $d$-SPC and the solution set $ F = \mathrm{Fix}(T)\cap A^{-1}(Q) \neq \emptyset $. Let $ \{x^k\}_{k=0}^\infty  $ be the sequence generated by Algorithm~\ref{alg:plm}, then $ \{x^k\}_{k=0}^\infty  $ converges to some $ x^\infty\in F $.
\end{theorem}
\begin{proof}
	Since $L_{\tau}$ is $1$-SQNE with $ \mathrm{Fix}(L_{\tau}) = A^{-1}(Q)$, and $ T_w $ is $ \frac{1-d-w}{1-d}$-SQNE, then their composition $ T_w\circ L_{\tau} $ is $\rho$-SQNE ($\rho =\frac{1}{2}\min\{1,\frac{1-d-w}{w}\}$) with $ \mathrm{Fix}(T_w\circ L_{\tau}) = \mathrm{Fix}(T)\cap A^{-1}(Q) =F$ from \cite[Theorem 2.1.48]{cegielski2012iterative}. For any point $ x^*\in F $, we have
	\begin{equation*}	\normm{x^{k+1}-x^*}^2\leq \normm{x^{k}-x^*}^2-\rho\normm{x^{k+1}-x^k}^2.
	\end{equation*}
	So $ \{x^k\}_{k=0}^\infty $ is Fej\'er monotone with respect to $ F $, and $ \{\normm{x^k-x^*}^2\}_{k=0}^\infty $ converges. Thus
	\begin{equation*}	\normm{x^{k+1}-x^k} = \normm{T_w({L}_{\tau}x^k)-x^k} \to 0.
	\end{equation*}

	Let $x^*= P_F(x^0)$, then$$\{ x^k \}_{k=0}^\infty\subset B(P_F(x^0),r) = \{x\in \mathcal{H}_1: \left\| x-P_F(x^0) \right\|\leq r \},
    $$
	where $r =\mathrm{d}(x^0,F)=\inf_{z\in F}\left\| x^0-z \right\| $. Let $B_1 = B(P_F(x^0),r)$ and
	\begin{equation*}
		B_2 = \{y\in \mathcal{H}_2: \left\| y-AP_F(x^0) \right\| \leq r \left\| A \right\|  \}.
	\end{equation*}
	If $x\in B_1$, then $Ax\in B_2$, we have $		B_1 \subset A^{-1}(B_2)$. By~\cite[Theorem 5.3]{AndrzejCegielski2020}, $L_\tau$ is weakly regular over $A^{-1}(B_2)$, where the definition is shown in \cite[Definitions 3.1 and 4.1]{Cegielski2018}, i.e., for any $\{x^k\}\subset A^{-1}(B_2)$, if $x^{n_k}\rightharpoonup x^{\infty} $ and $L_\tau x^k - x^k \to 0$ as $k \to \infty$, then $x^{\infty} \in A^{-1}(B_2)$. Hence $L_\tau$ is also weak regular over $B_1$. By~\cite[Corollary 5.6]{Cegielski2018}, the composition  $ T_w\circ {L}_{\tau}$ is weakly regular over $B(P_F(x^0),r)$. By weak regularity of $T_w\circ L_{\tau}$, and any weak cluster point of $\{x^k\}$ is in $F$, which shows that $x^k\to x^{\infty} \in F$~\cite[Theorem 2.16 and Proposition 1.6]{Bauschke1996}. Let $ \mathcal{H}= \mathbb{R}^n$ be finite-dimensional, weak convergence is equivalent to strong convergence, then $ x^k\to x^\infty $.   
 \end{proof}
\begingroup
\setlength{\tabcolsep}{5pt}
\section{Numerical experiments}
\label{sec:experiments}

We report Gaussian deblurring and super-resolution, followed by RGB
deblurring with Poisson observations at three count levels.
The experiments assess reconstruction quality, data fidelity term, and
sensitivity to the discrepancy radius and denoiser weight. For the Gaussian
experiments,
we write $\sigma$ for
the observation-noise standard deviation and $\sigma_A$ for the standard
deviation of a Gaussian blur kernel. Unless stated otherwise, the noise
level is assumed known, so that $\sigma_\eta=\sigma$ in
$\rho=\epsilon\sigma_\eta\sqrt{m}$. Noise-level estimation is a separate
problem; see, for example,~\cite{IMMERKAER1996300}.

The Gaussian reconstruction results are peak signal-to-noise ratios
(PSNRs), in decibels; structural similarity (SSIM) was not recorded for
that study. Its compared learned methods use the same denoiser architecture. The saved
results permit comparison of these particular runs, but do not establish
a ranking under matched computational budgets or a common parameter
selection protocol.

\subsection{Learned SPC Denoiser}
\label{sec:denoiser-training}

The Gaussian study uses a 17-layer DnCNN~\cite{Zhang2017}. Following the
spectral-normalization approach of~\cite{ryu2019plug}, the intended
parameterization is
\begin{equation*}
  \mathcal R_\theta=\tfrac12(I+\mathcal D_\theta),
  \qquad T=I-\mathcal R_\theta
           =\tfrac12(I-\mathcal D_\theta).
\end{equation*}
If the complete map $\mathcal D_\theta$ is nonexpansive, then both
$\mathcal R_\theta$ and $T$ are firmly nonexpansive: they are averages of
the identity with the nonexpansive maps $\mathcal D_\theta$ and
$-\mathcal D_\theta$, respectively. We retain the name FNE-DnCNN for this
construction. The name describes the intended operator property;
layerwise spectral normalization alone, without a bound for the complete
implemented network, does not certify it for the trained model.

Training uses $40\times40$ patches from the Berkeley segmentation
dataset~\cite{BSD}, with separate noise levels
$\sigma_{\mathrm{tr}}\in\{5,15,25\}$. The residual-learning objective is
\begin{equation*}
  \mathcal L(\theta;\sigma_{\mathrm{tr}})
  =\mathbb E_{ u\sim p,\,
     \eta\sim\mathcal N(0,\sigma_{\mathrm{tr}}^2 I)}
  \bigl\|\mathcal R_\theta( u+\eta)
             -\eta\bigr\|^2,
\end{equation*}
where $p$ denotes the clean-image distribution. Adam is run for
50 epochs with batch size 128. The learning rate is $10^{-3}$ for the
first 25 epochs and $10^{-4}$ thereafter. The reported training time is
approximately 2.56 hours per noise level on one NVIDIA A800 GPU with
80 GB of memory. The restoration methods are implemented in PyTorch.

For RGB images, we directly used the pretrained SPC DRUNet model from~\cite{Wei2024}. Here, we used the \texttt{07SPC.pth} checkpoint\footnote{https://github.com/FizzzFizzz/New-baseline-for-DRUNet-under-different-assumptions}.
\subsection{Convergence on data fidelity}
\label{sec:discrepancy-histories}

Figure~\ref{fig:data-fidelity} compares the recorded data fidelity of RED with steepest descent (RED-SD)~\cite{Romano2017},
RED-PRO~\cite{cohen2021regularization},
PnP-FBS~\cite{ryu2019plug}, and PLM on the grayscale image Peppers.
The observation noise is $\sigma=2.55$, the Gaussian kernel has
$\sigma_A=1.6$, and the PLM discrepancy factor is $\epsilon=0.95$.
The histories contain 500 iterations. PLM reaches a smaller recorded
data fidelity term than the comparison methods in these runs.

These scalar traces measure agreement with the observations. They do
not establish convergence of the iterates, convergence to a common
fixed point, or improved reconstruction quality. In particular, a
smaller discrepancy can reflect a closer fit to the noise. The
convergence conclusion of Theorem~\ref{thm:convergence} remains
conditional on its operator, parameter, and feasibility assumptions.
The saved traces do not include iterate differences or denoiser
fixed-point residuals, and their exact normalization cannot be
independently verified from the available plotting code.

\begin{figure}[tbp]
  \centering
  \begin{minipage}[t]{0.4\linewidth}
    \centering
    \includegraphics[width=\linewidth]{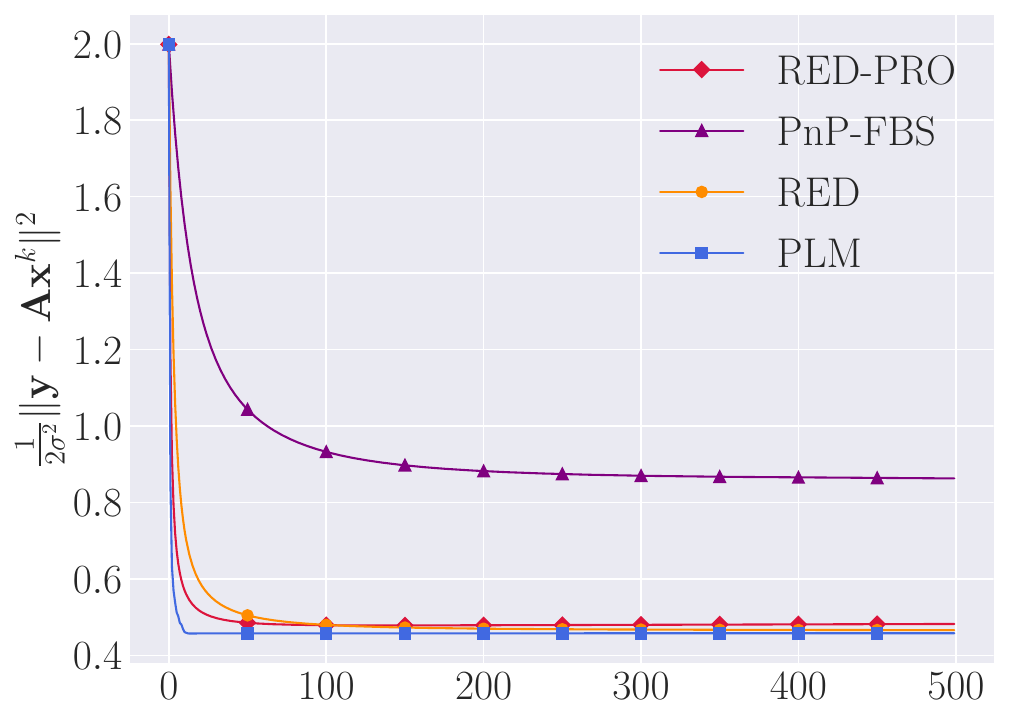}
    \par\smallskip {\small (a) Gaussian blur.\par}
  \end{minipage}
  \begin{minipage}[t]{0.4\linewidth}
    \centering
    \includegraphics[width=\linewidth]{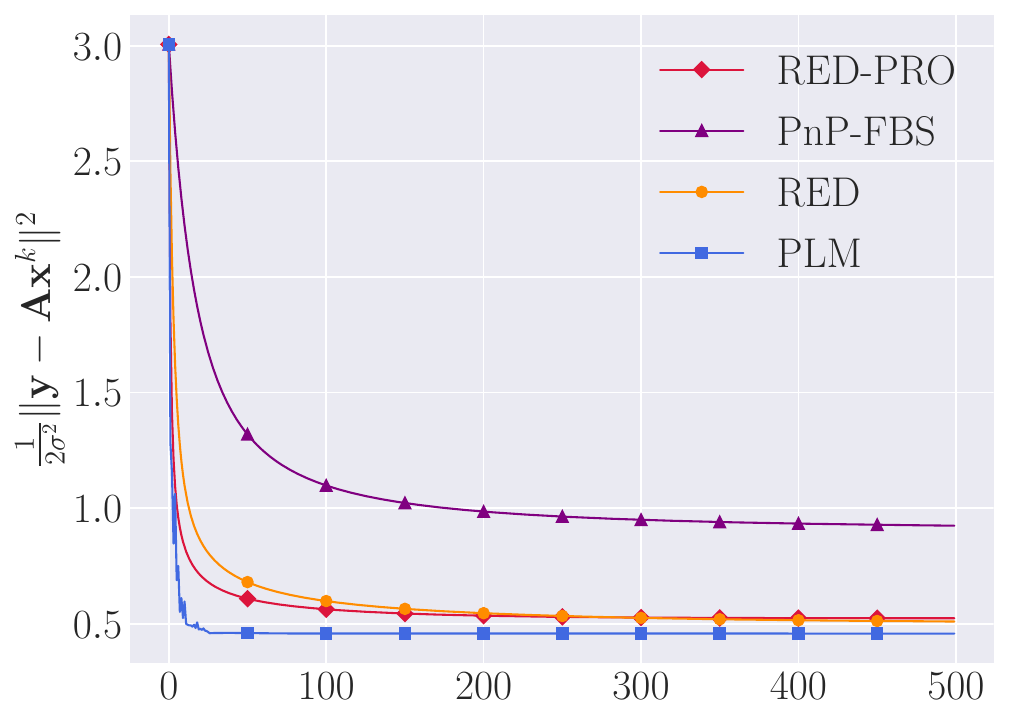}
    \par\smallskip {\small (b) Uniform blur.\par}
  \end{minipage}
  \caption{The data fidelity term $\frac{1}{2\sigma^2} \normm{{A}{x}-{y}}^2$ during the iterations for Gaussian blur kernel (a) and Uniform blur kernel (b).}
  \label{fig:data-fidelity}
\end{figure}

\subsection{Gaussian deblurring and super-resolution tasks}
\label{sec:parameter-sensitivity}
For sensitivity to the discrepancy radius and denoiser weight. The first parameter study uses the 12 grayscale test images referred to
as Set12, Gaussian blur with $\sigma_A=1.6$, and noise $\sigma=2.55$.
Figure~\ref{fig:w_e_PSNR_colorbar} reports the stored PSNR summary for
all 231 pairs in
\[
 (w,\epsilon)\in\{0,0.1,\ldots,1\}
                  \times\{0.8,0.82,\ldots,1.2\}.
\]
The largest stored value occurs at $(w,\epsilon)=(0.2,0.9)$.
This is a maximum over the sampled grid for this experiment, rather
than a universal parameter choice. The row $w=0$ removes the denoiser
step and is included as an ablation; it lies outside the positive-weight
assumption of Theorem~\ref{thm:convergence}. Values $\epsilon>1$ simply
specify larger discrepancy balls.

\begin{figure}[tbp]
  \centering
  \includegraphics[width=0.4\linewidth]{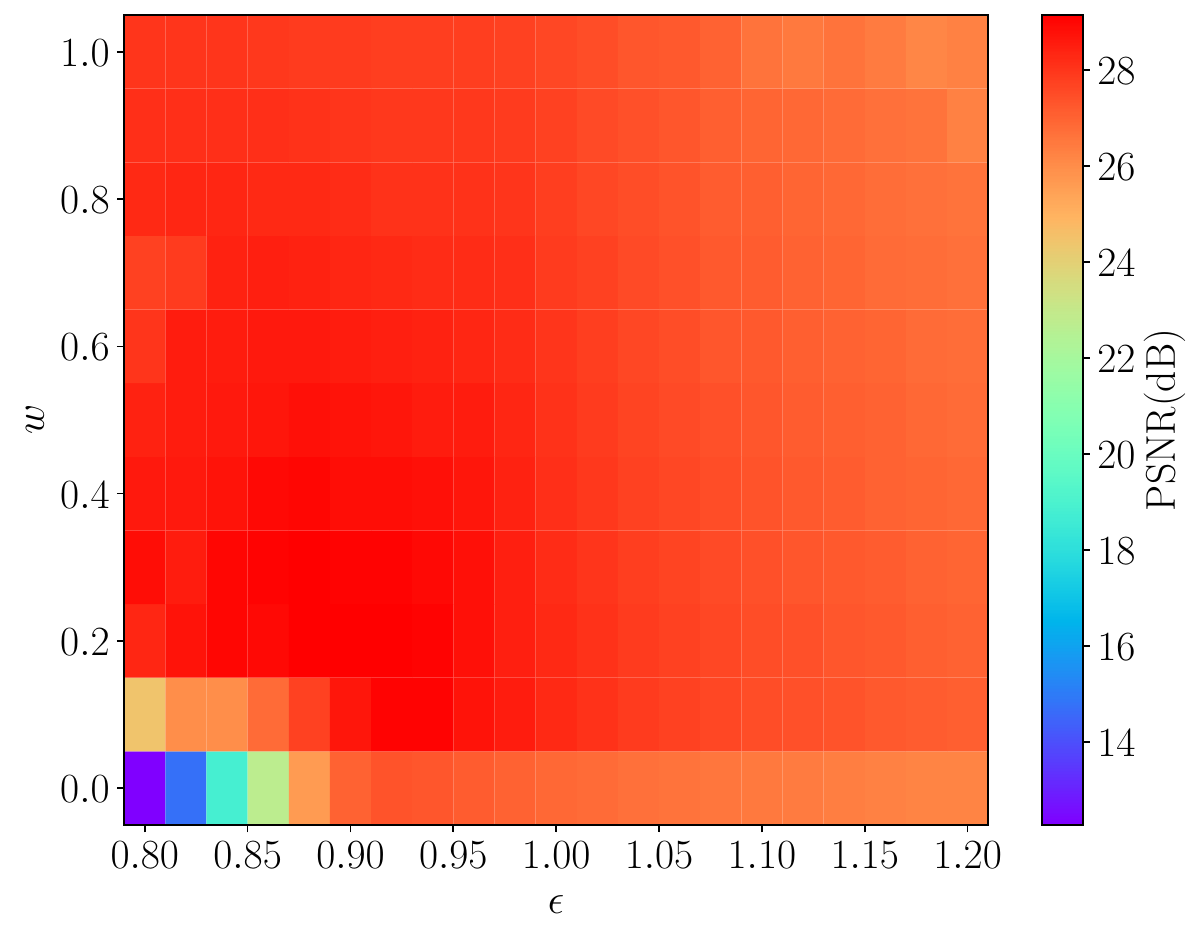}
  \caption{PSNR(dB) with various settings of $w$ and $\epsilon$.}
  \label{fig:w_e_PSNR_colorbar}
\end{figure}

A second study uses Set12, Gaussian blur with $\sigma_A=1.2$, and
$\sigma=5$. The saved arrays and plotting script specify 20 uniformly
spaced RED regularization weights in $[0,0.2]$ and 10 step sizes
$s\in\{41,42,\ldots,50\}$. For the quadratic data term,
$L=\|A\|^2/\sigma^2$. With the reported estimate
$\|A\|\approx1$, the largest sampled step is approximately
$2/L$ and is therefore at the boundary of, rather than strictly within,
the usual open interval $(0,2/L)$ for the quadratic gradient step.
Moreover, this data-term condition alone is not a convergence
condition for an entire RED iteration with a nonlinear denoiser.
Consequently, this sweep is a sensitivity study, not a comparison
restricted to theoretically admissible settings for every method.

The PLM envelope uses the parameter grids
\[
\epsilon\in\{0.9,0.92,0.94,0.96,0.98\},\qquad
w\in\{0,0.1,\ldots,1\}.
\]
In
Figure~\ref{fig:robustness-adaptivity}, each curve averages the
image-wise PSNRs and then averages over the parameter represented by
the shaded band. The band shows the corresponding minimum and maximum,
not statistical uncertainty. The PLM curves vary less over the tested
positive weights than the RED curves do over their tested settings.
The two sweeps cover different parameter ranges, so this observation
does not imply uniform robustness. The adaptive Landweber scaling
avoids explicitly prescribing an operator-norm-based step size, but
the discrepancy factor and denoiser weight still require selection.

\begin{figure}[tbp]
  \centering
  \begin{minipage}[t]{0.35\linewidth}
    \centering
    \includegraphics[width=\linewidth]{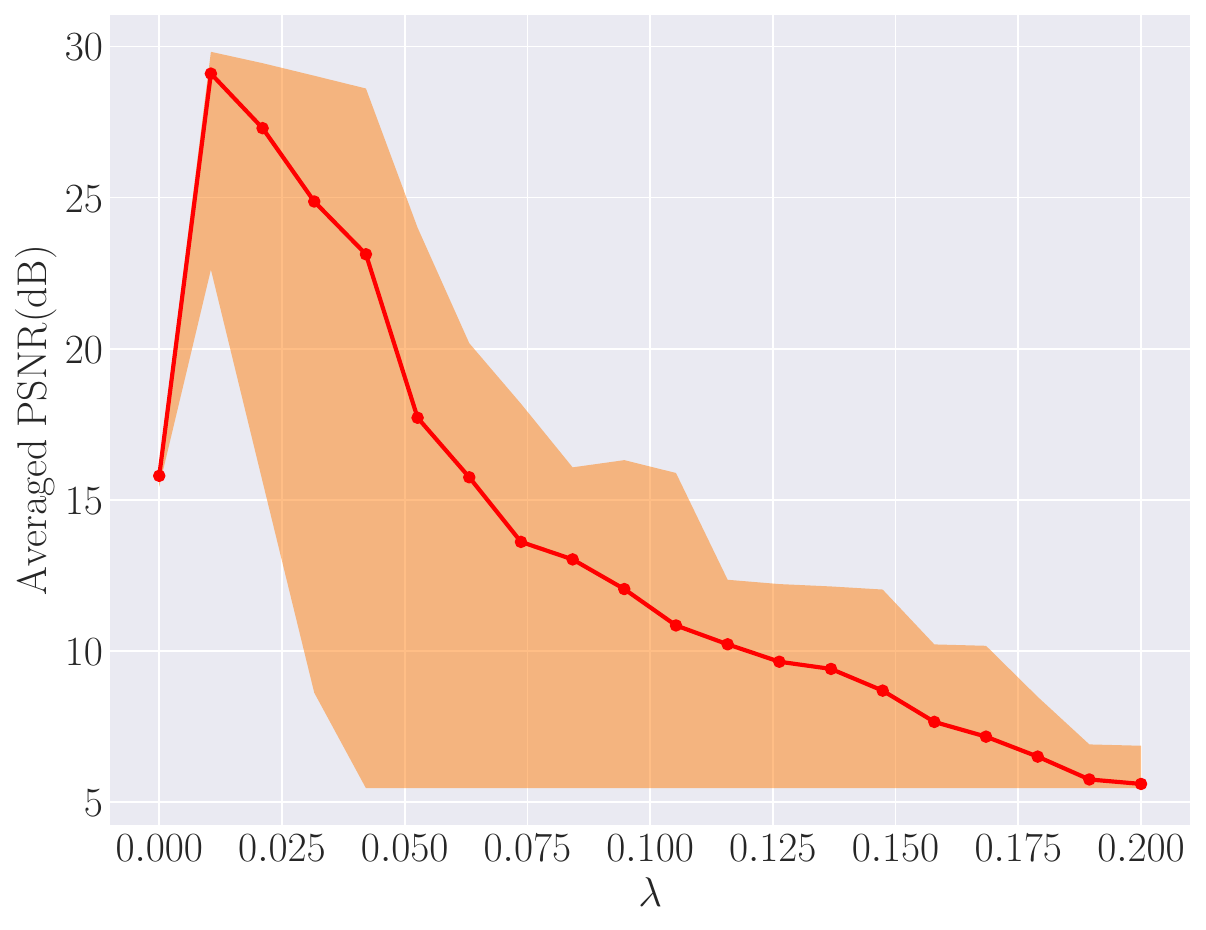}
    \par\smallskip {\small (a) RED: variation over step sizes.\par}
  \end{minipage}
  \begin{minipage}[t]{0.35\linewidth}
    \centering
    \includegraphics[width=\linewidth]{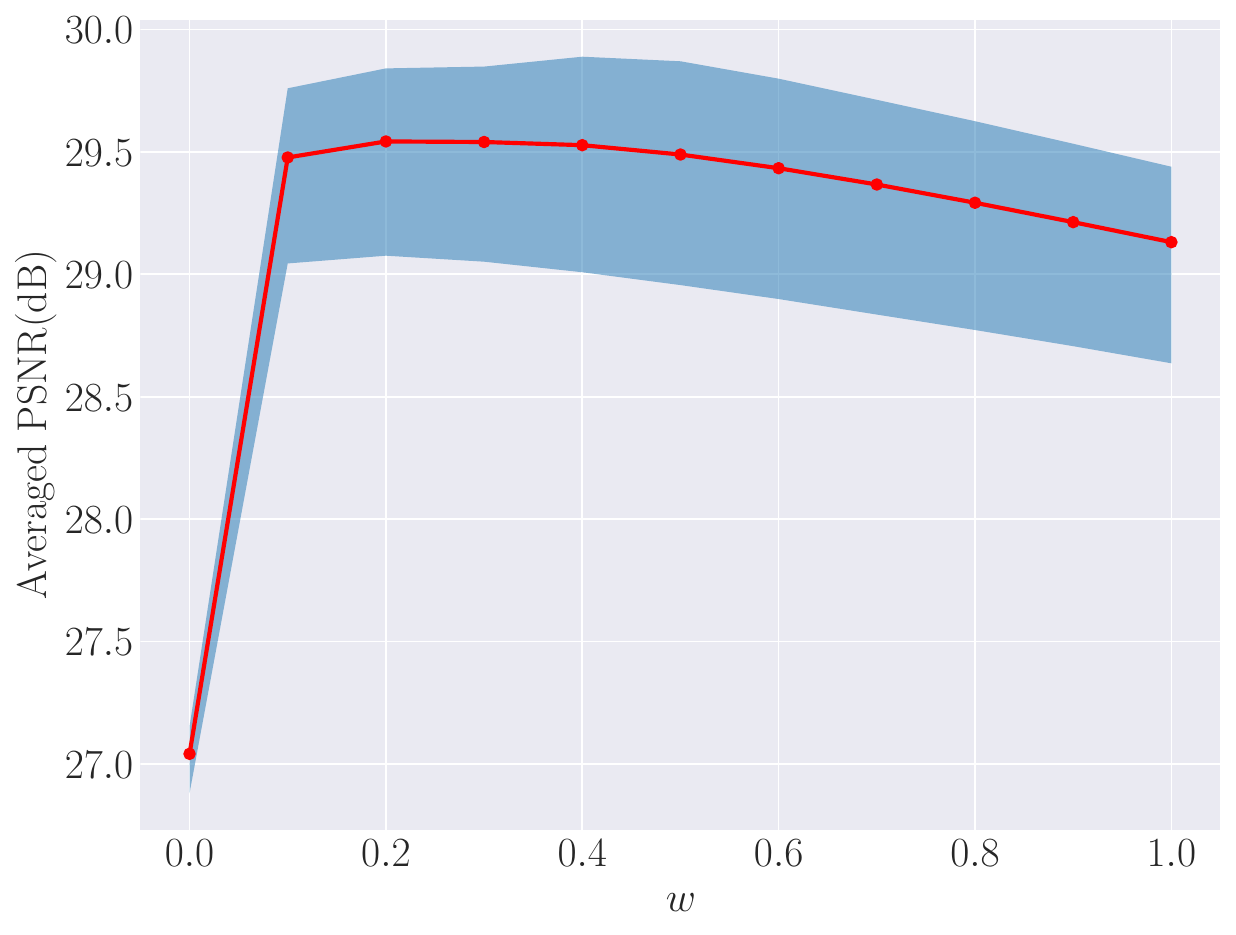}
    \par\smallskip {\small (b) PLM: variation over discrepancy factors.\par}
  \end{minipage}
  \caption{Parameter sensitivity for Gaussian deblurring with
  $\sigma_A=1.2$ and $\sigma=5$. Solid curves are averages across the
  swept parameter after averaging over the 12 images; shaded bands
  give the minimum and maximum across that parameter.}
  \label{fig:robustness-adaptivity}
\end{figure}

For reconstruction quality. The deblurring comparison uses either a $9\times9$ uniform kernel or a Gaussian kernel with $\sigma_A=1.6$, and observation noise
$\sigma=2.55$. For super-resolution, the clean image is blurred by a
$7\times7$ Gaussian kernel with $\sigma_A=1.6$, downsampled by a
factor of two in each spatial direction, and then corrupted by
Gaussian noise with $\sigma=2.55$.

For the individual-image deblurring results, PLM uses $w=0.1$ with
$\epsilon=0.9$ for Gaussian blur and $\epsilon=0.95$ for uniform blur.
The reported super-resolution weight is also $w=0.1$. Its discrepancy
rule is $\rho=\sigma\sqrt{N}-0.2$, where $N$ is described as a pixel
count in the experiment record. Whether $N$ counts high-resolution or
measurement pixels is not documented; consequently, the exact
measurement-space calibration of that experiment remains unspecified.

\begin{table}[tbp]
  \centering
  \caption{Deblurring results of gray images compared with different RED methods and PnP-FBS under the noise level $ \sigma =2.55 $. All algorithms use FNE-DnCNN}
  \label{tab:deblurring}
  \begin{tabular}{lcccccccc}
    \toprule
    \multirow{2}{*}{Algorithms}
      & \multicolumn{4}{c}{Uniform blur kernel}
      & \multicolumn{4}{c}{Gaussian blur kernel($\sigma_{A}=1.6$)} \\
    \cmidrule(lr){2-5}
    \cmidrule(lr){6-9}
      & House & Boats & Couple & Peppers
      & House & Boats & Couple & Peppers \\
    \midrule
    PnP-FBS~\cite{ryu2019plug}
      & 27.01 & 24.80 & 24.51 & 23.46
      & 30.47 & 27.34 & 26.89 & 25.61 \\
    RED~\cite{Romano2017}
      & 30.44 & 27.42 & 27.35 & 27.26
      & 32.36 & \textbf{29.56} & \textbf{29.19} & 27.18 \\
    RED-PRO~\cite{cohen2021regularization}
      & 30.31 & 27.18 & 27.07 & 27.29
      & \textbf{32.37} & 29.36 & 28.97 & 27.42 \\
    CRED~\cite{Cascarano2023ConstrainedRB}
      & 31.24 & 28.33 & 28.34 & 28.32
      & 32.28 & 29.44 & 28.70 & 29.11 \\
    PLM
      & \textbf{32.29} & \textbf{28.91} & \textbf{28.87} & \textbf{29.04}
      & 31.25 & 29.53 & \textbf{29.24} & \textbf{27.74} \\
    \bottomrule
  \end{tabular}
\end{table}

\begin{table}[tbp]
  \centering
  \caption{Super-resolution results of gray images compared with different RED methods and PnP-FBS under the noise level $\sigma=2.55$. All algorithms use FNE-DnCNN.}
  \label{tab:super-resolution}
  \begin{tabular}{lrrrrr}
    \toprule
    Method & House & Boats & Couple & Peppers & Man \\
    \midrule
    PnP-FBS~\cite{ryu2019plug} & 27.76 & 25.35 & 25.08 & 24.13 & 26.17 \\
    RED~\cite{Romano2017}     & 31.58 & 28.35 & 27.91 & 26.45 & 29.10 \\
    RED-PRO~\cite{cohen2021regularization} & 31.38 & 28.10 & 27.68 & 26.47 & 28.85 \\
    CRED~\cite{Cascarano2023ConstrainedRB}   & 31.41 & 28.33 & 27.94 & 26.66 & 29.08 \\
    PLM     & \textbf{31.88} & \textbf{28.55} & \textbf{28.13}
            & \textbf{27.20} & \textbf{29.26} \\
    \bottomrule
  \end{tabular}
\end{table}

PLM has the largest recorded PSNR in six of the eight deblurring
columns of Table~\ref{tab:deblurring} and all five super-resolution
columns of Table~\ref{tab:super-resolution}. It is not best on House
or Boats under Gaussian blur. Figure~\ref{fig:house} shows a separate uniform-deblurring example at the larger noise level $\sigma=25$. The PSNRs in this figure are consistent, to two decimal places, with direct evaluation of the
saved 8-bit images against the saved ground truth. This example illustrates the recorded visual differences between the methods
under stronger noise. Table~\ref{tab:cred-comparison} compares PLM and
CRED~\cite{Cascarano2023ConstrainedRB} on Set12, BSD68, and an eight-image subset denoted BSD-sub. CRED uses the defaults reported for that experiment. For PLM, the recorded uniform-blur discrepancy factor is $\epsilon=0.98$; the Gaussian-blur rule is $\rho=\sigma\sqrt{m}-0.2$, since the measurements and images have
the same dimension in these deblurring experiments. The tabulated average PSNRs favor PLM in these four settings, with
differences ranging from $0.04$ to $2.78$ dB. No uncertainty estimates or results from repeated noise realizations are available, so the
smallest differences should not be interpreted as evidence of a statistically reliable improvement.
Figure~\ref{fig:cameraman} provides a further Gaussian-deblurring example at $\sigma=\sqrt{2}$. Its reported PSNRs also agree, to two decimal places, with evaluation of the saved 8-bit images.
\begin{figure}[tbp]
  \centering
  \begin{minipage}[t]{0.30\linewidth}
    \centering
    \includegraphics[width=0.8\linewidth]{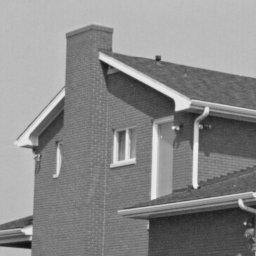}
    \par\smallskip {\small (a) Ground truth.\par}
  \end{minipage}\hfill
  \begin{minipage}[t]{0.30\linewidth}
    \centering
    \includegraphics[width=0.8\linewidth]{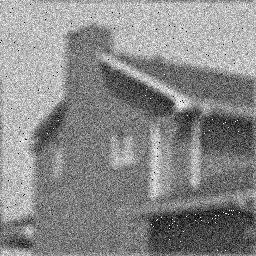}
    \par\smallskip {\small (b) Degraded: 18.45 dB.\par}
  \end{minipage}\hfill
  \begin{minipage}[t]{0.30\linewidth}
    \centering
    \includegraphics[width=0.8\linewidth]{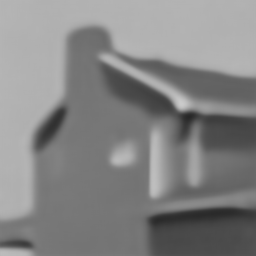}
    \par\smallskip {\small (c) RED: 22.63 dB.\par}
  \end{minipage}
  \par\medskip
  \begin{minipage}[t]{0.30\linewidth}
    \centering
    \includegraphics[width=0.8\linewidth]{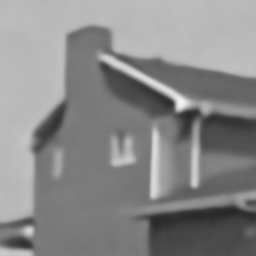}
    \par\smallskip {\small (d) RED-PRO: 25.45 dB.\par}
  \end{minipage}\hfill
  \begin{minipage}[t]{0.30\linewidth}
    \centering
    \includegraphics[width=0.8\linewidth]{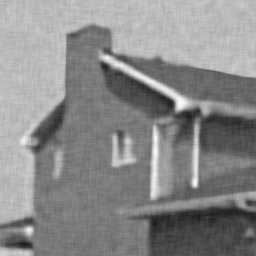}
    \par\smallskip {\small (e) CRED: 26.41 dB.\par}
  \end{minipage}\hfill
  \begin{minipage}[t]{0.30\linewidth}
    \centering
    \includegraphics[width=0.8\linewidth]{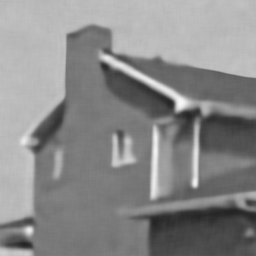}
    \par\smallskip {\small (f) PLM: 26.66 dB.\par}
  \end{minipage}
  \caption{Uniform deblurring of House at noise level $\sigma=25$.
  The original image files are shown without altering their pixel values.}
  \label{fig:house}
\end{figure}

\begin{table}[tbp]
  \centering
  \caption{Reported dataset-average PSNR (dB) for CRED and PLM with
  the common FNE-DnCNN construction. BSD-sub contains eight grayscale
  images. Bold indicates the larger value in each setting.}
  \label{tab:cred-comparison}
  \begin{tabular}{lrrrr}
    \toprule
    & \multicolumn{2}{c}{Uniform blur, $\sigma=2.55$}
    & \multicolumn{2}{c}{Gaussian blur, $\sigma=5$} \\
    \cmidrule(lr){2-3}\cmidrule(lr){4-5}
    Method & Set12 & BSD-sub & Set12 & BSD68 \\
    \midrule
    CRED~\cite{Cascarano2023ConstrainedRB} & 22.29 & 29.98 & 27.70 & 30.31 \\
    PLM & \textbf{25.07} & \textbf{30.26}
        & \textbf{27.85} & \textbf{30.35} \\
    \bottomrule
  \end{tabular}
\end{table}

\begin{figure}[!htb]
  \centering
  \begin{minipage}[t]{.23\linewidth}
        \centering
        \subfigure[Ground-truth\label{fig:cameraman GT}]{
            \begin{tikzpicture}[spy using outlines={rectangle,blue,magnification=5,size=1.4cm, connect spies}]
                \node {\includegraphics[height=3cm]{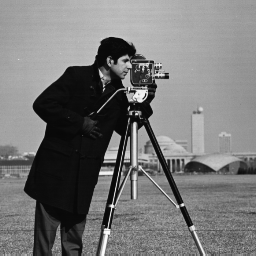}};
                \spy on (-0.3,-1.35) in node [left] at (1.5,0.8);
            \end{tikzpicture}
        }
    \end{minipage}
    \begin{minipage}[t]{.23\linewidth}
        \centering
        \subfigure[Degraded image\label{fig:cameraman degraded}]{
            \begin{tikzpicture}[spy using outlines={rectangle,blue,magnification=5,size=1.4cm, connect spies}]
                \node {\includegraphics[height=3cm]{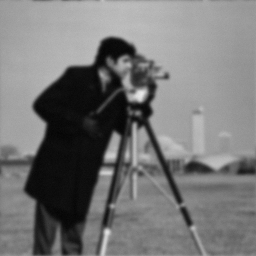}};
                \spy on (-0.3,-1.35) in node [left] at (1.5,0.8);
            \end{tikzpicture}
        }
    \end{minipage}
  \begin{minipage}[t]{0.23\linewidth}
    \centering
    \subfigure[CRED ($27.37$ dB)\label{fig:cameraman by CRED}]{
            \begin{tikzpicture}[spy using outlines={rectangle,blue,magnification=5,size=1.4cm, connect spies}]
                \node {\includegraphics[height=3cm]{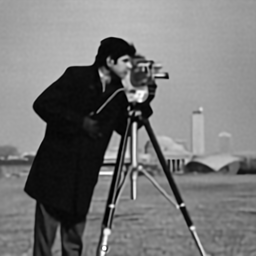}};
                \spy on (-0.3,-1.35) in node [left] at (1.5,0.8);
            \end{tikzpicture}
        }
  \end{minipage}
  \begin{minipage}[t]{0.23\linewidth}
    \centering
    \subfigure[PLM ($27.82$ dB)\label{fig:cameraman by PLM}]{
      \begin{tikzpicture}[spy using outlines={rectangle,blue,magnification=5,size=1.4cm, connect spies}]
          \node {\includegraphics[height=3cm]{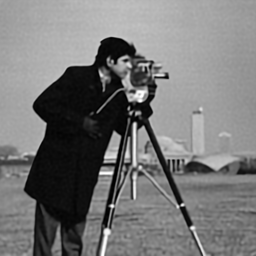}};
          \spy on (-0.3,-1.35) in node [left] at (1.5,0.8);
      \end{tikzpicture}
    }
  \end{minipage}
  \caption{Gaussian deblurring of Cameraman with noise level $\sigma=\sqrt{2}$.}
  \label{fig:cameraman}
\end{figure}

\subsection{Poisson observations and evaluation protocol}
\label{sec:nongaussian-protocol}

We extend the RGB deblurring comparison to Poisson peaks $P=100$ and
$P=40$ on six test images, and to $P=50$ on all 68 images in the
\texttt{CBSD68} dataset. Despite its directory name, this last set contains 68 images. Each image has $480\times320$ pixels, up to orientation. The measurement model is
\[
 c_i\sim\operatorname{Poisson}\bigl(P(Ax^\dagger)_i\bigr),
 \qquad y_i=c_i/P.
\]
The extension uses the eighth Levin blur kernel, circular convolution,
no downsampling, and seed~0. Methods for the same image and peak receive
the same floating-point observation; values above one are retained by
the solvers. The displayed observations are clipped, quantized versions.

We compare CoCo-ADMM~\cite{wei2026learning}, CoCo-PEGD~\cite{wei2026learning}, HSD-TV with the channelwise TV~\cite{ono2013poisson},
HSD-TV$^*$ with the joint RGB TV~\cite{ono2013poisson}, HSD-DNN with the deep denoising network~\cite{ono2013poisson}, B-PnP~\cite{hurault2023convergent}, and PLM. All methods use their prescribed final outputs and recorded configurations. The $P=40$ and $P=100$ runs transfer the existing settings without additional tuning for those peaks. The new Poisson runs disable TF32 and use CPU normalization. In particular, the 68-image $P=50$ averages use the newly computed outputs throughout, without mixing in the earlier $P=50$ runs.





\subsection{Comparisons with different Poisson peaks}
\label{sec:poisson-extension}
Table~\ref{tab:poisson-peak50-cbsd68} reports the averages over the CBSD dataset. CoCo-ADMM has the largest mean PSNR and SSIM. The proposed PLM achieves the second highest performance, improving over HSD with deep denoiser by $0.0549$ dB. Tables~\ref{tab:poisson-peak100} and~\ref{tab:poisson-peak40} compare all seven methods on the same eight images, at the two additional count levels. The two panels within each table list four
images apiece, followed by the mean over all eight images. At $P=100$, PLM attains a mean PSNR of $26.4756$ dB and SSIM of $0.71$. Compared with CoCo-ADMM, they achieve similar performance, so the two are effectively tied at the displayed precision. Relative to HSD with deep denoiser, the mean improvement is $0.1248$ dB.

At $P=40$, CoCo-PEGD has the highest mean PSNR and SSIM, $25.8702$ dB and $0.708545$, respectively. PLM obtains $25.8124$ dB and $0.704184$, below HSD-DNN by $0.0558$ dB
and approximately $0.000040$ SSIM. Thus the relative performance of the two PLM implementations changes with the count level. Figure~\ref{fig:poisson-peak100-0009} shows image 0009 at $P=100$, PLM achieves the best visualization performance. The corresponding panels for image 0010 at $P=100$ and $P=40$ are collected in
the supplementary material.

\begin{table}[tbp]
  \centering
  \caption{Averaged PSNR (dB) and SSIM for Poisson deblurring at
  $\mathrm{peak}=50$ in the \texttt{CBSD68} dataset.}
  \label{tab:poisson-peak50-cbsd68}
  \begin{tabular}{lrr}
    \toprule
    Method& PSNR (dB) & SSIM \\
    \midrule
    Observation & 17.36 & 0.1240 \\
    \midrule
    CoCo-ADMM~\cite{wei2026learning}  & \textbf{25.44} & \textbf{0.6795} \\
    CoCo-PEGD~\cite{wei2026learning}   & 25.23 & 0.6698 \\
    HSD-TV~\cite{ono2013poisson}  & 23.55 & 0.5773 \\
    HSD-TV$^*$~\cite{ono2013poisson}  & 24.04 & 0.6040 \\
    HSD-DNN~\cite{ono2013poisson}  & 25.27 & 0.6695 \\
    B-PnP~\cite{hurault2023convergent}  & 24.89 & 0.6601 \\
    PLM & \underline{25.32} & \underline{0.6735} \\
    \bottomrule
  \end{tabular}
\end{table}
\begin{table}[tbp]
  \centering
  \caption{Averaged PSNR (dB) and SSIM for Poisson deblurring at $\mathrm{peak}=100$ in the \texttt{CBSD68} dataset.}
  \label{tab:poisson-peak100}
\scalebox{0.7}{%
\begin{tabular}{lcccccc}
  \toprule
  Method & img1 & img2 & img3 & img4 & img5 & img6 \\
  \midrule
  CoCo-ADMM~\cite{wei2026learning}
    & 35.48 / 0.9549
    & \textbf{24.83} / 0.6206
    & \textbf{31.06} / 0.8116
    & \textbf{25.33} / \textbf{0.6298}
    & \textbf{25.09} / \textbf{0.6516}
    & 25.29 / 0.6550 \\
  CoCo-PEGD~\cite{wei2026learning}
    & 35.46 / 0.9567
    & 24.67 / 0.6103
    & 30.84 / 0.8070
    & 25.21 / 0.6235
    & 25.01 / 0.6455
    & 25.22 / 0.6518 \\
  HSD-TV~\cite{ono2013poisson}
    & 33.53 / 0.9267
    & 23.80 / 0.5700
    & 29.89 / 0.7886
    & 24.15 / 0.5770
    & 23.58 / 0.5890
    & 23.67 / 0.5998 \\
  HSD-TV$^*$~\cite{ono2013poisson}
    & 34.26 / 0.9335
    & 24.24 / 0.6003
    & 30.50 / 0.8022
    & 24.67 / 0.6049
    & 24.12 / 0.6190
    & 24.29 / 0.6276 \\
  HSD-DNN~\cite{ono2013poisson}
    & \textbf{36.37} / \textbf{0.9608}
    & 24.74 / 0.6184
    & 30.58 / 0.8045
    & 25.20 / 0.6250
    & 24.80 / 0.6386
    & 25.52 / 0.6655 \\
  B-PnP~\cite{hurault2023convergent} 
    & 34.90 / 0.9500
    & 24.46 / \textbf{0.6249}
    & 30.70 / \textbf{0.8155}
    & 24.71 / 0.6234
    & 24.42 / 0.6394
    & 24.93 / 0.6533 \\
 PLM
    & 36.29 / 0.9602
    & 24.78 / 0.6198
    & 30.63 / 0.8044
    & 25.25 / 0.6271
    & 24.84 / 0.6399
    & \textbf{25.58} / \textbf{0.6682} \\
  \bottomrule
\end{tabular}%
}
\end{table}

\begin{table}[tbp]
  \centering
  \caption{Averaged PSNR (dB) and SSIM for Poisson deblurring at $\mathrm{peak}=40$ in the \texttt{CBSD68} dataset.}
  \label{tab:poisson-peak40}
  \scalebox{0.7}{%
\begin{tabular}{lcccccc}
  \toprule
  Method & img1 & img2 & img3 & img4 & img5 & img6 \\
  \midrule
  CoCo-ADMM~\cite{wei2026learning}
    & 34.01 / 0.9295
    & 24.12 / 0.6092
    & 30.35 / 0.7993
    & 24.69 / 0.6204
    & 24.43 / 0.6451
    & 24.64 / 0.6429 \\
  CoCo-PEGD~\cite{wei2026learning}
    & \textbf{34.80} / \textbf{0.9519}
    & 24.21 / \textbf{0.6115}
    & 30.51 / 0.8073
    & 24.79 / \textbf{0.6252}
    & 24.54 / \textbf{0.6497}
    & \textbf{24.79} / \textbf{0.6513} \\
  HSD-TV~\cite{ono2013poisson}
    & 30.51 / 0.8469
    & 22.84 / 0.5071
    & 28.46 / 0.7066
    & 23.32 / 0.5247
    & 22.74 / 0.5295
    & 22.60 / 0.5468 \\
  HSD-TV$^*$~\cite{ono2013poisson}
    & 31.06 / 0.8529
    & 23.27 / 0.5367
    & 28.93 / 0.7165
    & 23.83 / 0.5508
    & 23.24 / 0.5560
    & 23.20 / 0.5747 \\
  HSD-DNN~\cite{ono2013poisson}
    & 34.80 / 0.9480
    & 24.21 / 0.6061
    & \textbf{30.73} / \textbf{0.8137}
    & 24.80 / 0.6176
    & 24.50 / 0.6377
    & 24.66 / 0.6498 \\
  B-PnP~\cite{hurault2023convergent}
    & 33.77 / 0.9340
    & 23.51 / 0.6051
    & 30.15 / 0.8065
    & 24.10 / 0.6147
    & 23.81 / 0.6279
    & 24.32 / 0.6464 \\
  PLM
    & 34.37 / 0.9387
    & \textbf{24.25} / 0.6103
    & 30.69 / 0.8120
    & \textbf{24.82} / 0.6214
    & \textbf{24.55} / 0.6428
    & 24.53 / 0.6446 \\
  \bottomrule
\end{tabular}%
}
\end{table}




\begin{figure}[p]
\centering
\begin{minipage}[t]{0.31\linewidth}
\centering
\includegraphics[width=.8\linewidth,height=0.25\textheight,keepaspectratio]{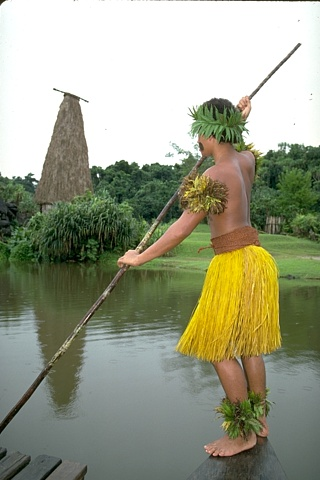}
\par\smallskip {\footnotesize (a) Clean image.\par}
\end{minipage}\hfill
\begin{minipage}[t]{0.31\linewidth}
\centering
\includegraphics[width=.8\linewidth,height=0.25\textheight,keepaspectratio]{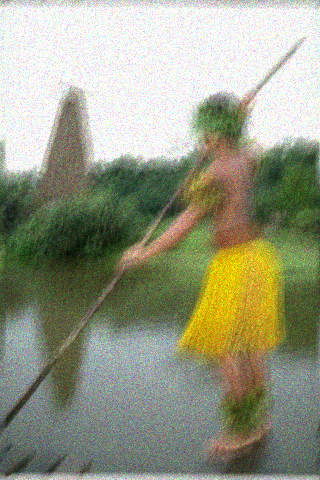}
\par\smallskip {\footnotesize (b) Observation.\\19.04 / 0.1935\par}
\end{minipage}\hfill
\begin{minipage}[t]{0.31\linewidth}
\centering
\includegraphics[width=.8\linewidth,height=0.25\textheight,keepaspectratio]{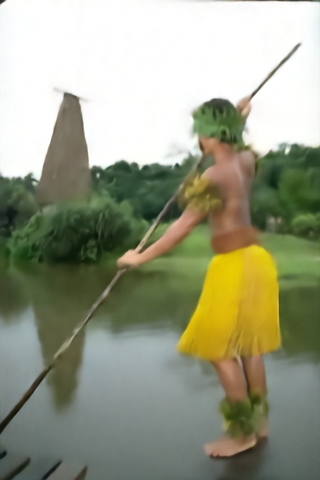}
\par\smallskip {\footnotesize (c) CoCo-ADMM.\\26.63 / 0.7554\par}
\end{minipage}
\begin{minipage}[t]{0.31\linewidth}
\centering
\includegraphics[width=.8\linewidth,height=0.25\textheight,keepaspectratio]{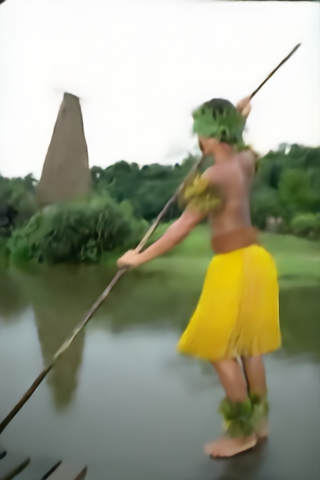}
\par\smallskip {\footnotesize (g) HSD-DNN.\\26.46 / 0.7538\par}
\end{minipage}\hfill
\begin{minipage}[t]{0.31\linewidth}
\centering
\includegraphics[width=.8\linewidth,height=0.25\textheight,keepaspectratio]{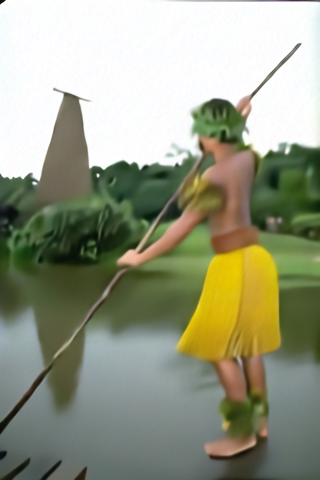}
\par\smallskip {\footnotesize (h) B-PnP.\\26.32 / 0.7484\par}
\end{minipage}\hfill
\begin{minipage}[t]{0.31\linewidth}
\centering
\includegraphics[width=.8\linewidth,height=0.25\textheight,keepaspectratio]{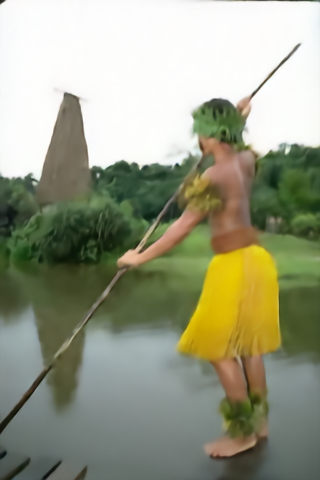}
\par\smallskip {\footnotesize (i) PLM.\\26.80 / 0.7655\par}
\end{minipage}
\caption{Poisson deblurring visualization of image 0009 at peak $P=100$.}
\label{fig:poisson-peak100-0009}
\end{figure}



\subsection{Salt-and-pepper deblurring}
\label{sec:pepper-experiments}

We compared the conventinal Chambolle--Pock algorithm (TV--$\ell_1$). A $9\times9$
uniform kernel is applied by circular convolution without downsampling. Each RGB scalar is independently replaced by zero with probability
$0.125$ and by one with probability $0.125$, giving total replacement probability $p=0.25$. Table~\ref{tab:pepper-tuned} retains the six displayed images, 0000--0005, from the earlier manuscript. The scores use clipped, 8-bit final outputs and the same full-image RGB PSNR/SSIM convention as the Poisson comparisons.

For each method, parameters were selected by the largest mean final-output PSNR over images 0008--0011 and seeds $0,1,2$, giving 12 validation image--seed pairs. One configuration per method was
then frozen before evaluation. Tuned PLM uses 1,000 outer iterations, each with 40 data corrections and one denoiser call, for 40,000 data corrections and 1,000 denoiser calls per image. Its recorded settings
are $\alpha=0.5$, $\beta=0.01$, denoiser noise parameter $0.025$, median initialization, and clipping. Tuned CP uses 12,000 iterations,
TV weight $0.025$, data weight one, joint RGB TV with Neumann differences, median initialization, and a box constraint. These budgets have different update costs and do not support an equal-time
or speed comparison. PLM has higher reported PSNR and SSIM on five of these six displayed
images; CP alogrithm is better on image 0000. Figure~\ref{fig:pepper-tuned2} shows the same two methods at the higher replacement probability $p=0.5$.

\begin{table}[!tbp]
  \centering
  \caption{Averaged PSNR (dB) and SSIM for retained salt-and-pepper deblurring comparison at $p=0.25$
  for the six displayed images 0000--0005.}
  \label{tab:pepper-tuned}
  \begingroup
  \footnotesize
  \setlength{\tabcolsep}{2pt}
  \begin{tabular*}{\linewidth}{@{\extracolsep{\fill}}lcccccc@{}}
    \toprule
    Method & img1 & img2 & img3 & img4 & img5 & img6 \\
    \midrule
    CP (TV--$\ell_1$)~\cite{chambolle2011first}
      & \textbf{46.11}/\textbf{0.9900}
      & 32.00/0.9129
      & 38.40/0.9567
      & 32.12/0.9099
      & 31.16/0.9053
      & 32.52/0.9036 \\
    PLM
      & 44.56/0.9886
      & \textbf{32.68}/\textbf{0.9250}
      & \textbf{38.82}/\textbf{0.9574}
      & \textbf{33.29}/\textbf{0.9292}
      & \textbf{32.00}/\textbf{0.9219}
      & \textbf{33.25}/\textbf{0.9174} \\
    \bottomrule
  \end{tabular*}
  \endgroup
\end{table}

\begin{figure}[!htbp]
\centering
\begin{minipage}[t]{0.22\linewidth}
\centering
\includegraphics[width=0.8\linewidth]{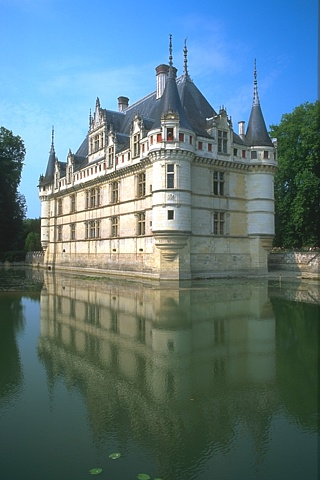}
\par\smallskip {\small (a) Clean image.\par}
\end{minipage}\hfill
\begin{minipage}[t]{0.22\linewidth}
\centering
\includegraphics[width=.8\linewidth]{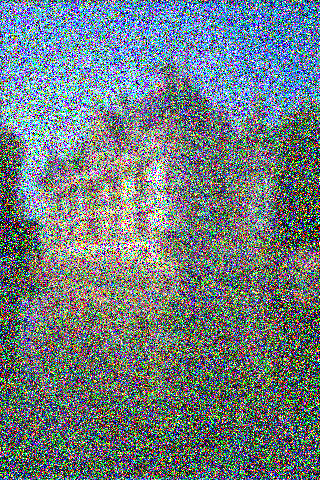}
\par\smallskip {\small (b) Observation.\\7.86 / 0.01\par}
\end{minipage}\hfill
\begin{minipage}[t]{0.22\linewidth}
\centering
\includegraphics[width=.8\linewidth]{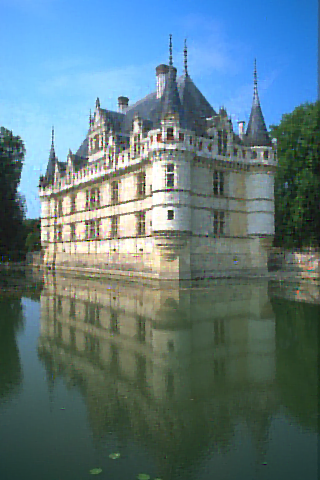}
\par\smallskip {\small (c) CP (TV--$\ell_1$).\\26.58 / 0.84\par}
\end{minipage}\hfill
\begin{minipage}[t]{0.22\linewidth}
\centering
\includegraphics[width=.8\linewidth]{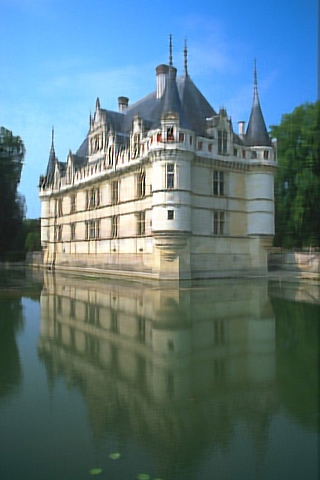}
\par\smallskip {\small (d) PLM.\\28.54 / 0.88\par}
\end{minipage}
\caption{Salt-and-pepper deblurring visualization for image 0010,
with a $9\times9$ uniform kernel and independent scalar replacement
probability $p=0.5$.}
\label{fig:pepper-tuned2}
\end{figure}

The tuned PLM radius is estimated from the observation by local interpolation and used with scale one. It is an empirical choice, not the finite-sample Bernstein radius in Proposition~\ref{prop:radius-sp}. For these six displayed images,
the recorded final $\ell_1$ residual-to-radius ratios range from $1.0000802$ to $1.0001994$, so the final outputs remain slightly outside the prescribed ball. 
\endgroup

\section{Conclusion}\label{sec:discussion}
Formulating imaging inverse problems as a fixed-point feasibility problem gives a direct way to couple a learned denoiser with a measurement set whose tolerance is chosen for the noise at hand. Replacing the discrepancy set changes only the data model, not the structure of the iteration or its convergence proof. The extrapolated Landweber operator avoids estimating $\|A\|$ and keeps every iterate in the measurement-feasible set. Its strong quasi-nonexpansiveness, together with the averaged relaxed denoiser, yields a strongly quasi-nonexpansive composition, and weak regularity and Fejér monotonicity then give convergence to a common feasible point whenever the constraints are consistent. Because the formulation links theory and practice, we expect PLM to extend to other computational imaging inverse problems and to all-in-one image restoration. Future work will address nonconvex feasibility problems with diffusion-model priors, develop projections onto the nonconvex manifold represented by a diffusion model, and establish convergence of PLM in that setting.

Noise statistics provide explicit initial thresholds without access to the clean image. Gaussian quantiles and the salt-and-pepper concentration bound quantify coverage of the noiseless measurements under their respective assumptions. The Poisson calibration is approximate and requires further care for dark, low-count regions. We can also learn, from large-scale data, the fidelity radius for Gaussian and non-Gaussian imaging inverse problems, thereby making PLM fully automated.

\FloatBarrier
\bibliographystyle{siamplain}
\bibliography{simods_original42}
\end{document}